\documentclass[10pt,twocolumn,letterpaper]{article}

\usepackage{cvpr}              % To produce the CAMERA-READY version
\usepackage{cuted}
\usepackage{multirow}
\definecolor{cvprblue}{rgb}{0.21,0.49,0.74}
\usepackage[pagebackref,breaklinks,colorlinks,allcolors=cvprblue]{hyperref}

\def\confName{CVPR}
\def\confYear{2027}

\title{FoleyStream: Real-Time Streaming Audio Generation for Long Videos}

\author{
    Mengmeng Ge$^{1,*}$ \qquad
    Takashi Isobe$^{1,*,\dagger}$ \qquad
    Weinong Wang$^{2}$ \\[2pt]
    Dong Zhou$^{1}$ \qquad
    Dong Li$^{1}$ \qquad
    Emad Barsoum$^{1}$ \\[4pt]
    $^{1}$Advanced Micro Devices, Inc. \qquad
    $^{2}$Xi'an Jiaotong University
}

\begin{document}
\maketitle
\begingroup
\renewcommand{\thefootnote}{\fnsymbol{footnote}}
\footnotetext[1]{Equal contribution.}
\footnotetext[2]{Corresponding author.}
\endgroup
\begin{strip}
    \centering
    \includegraphics[width=\textwidth]{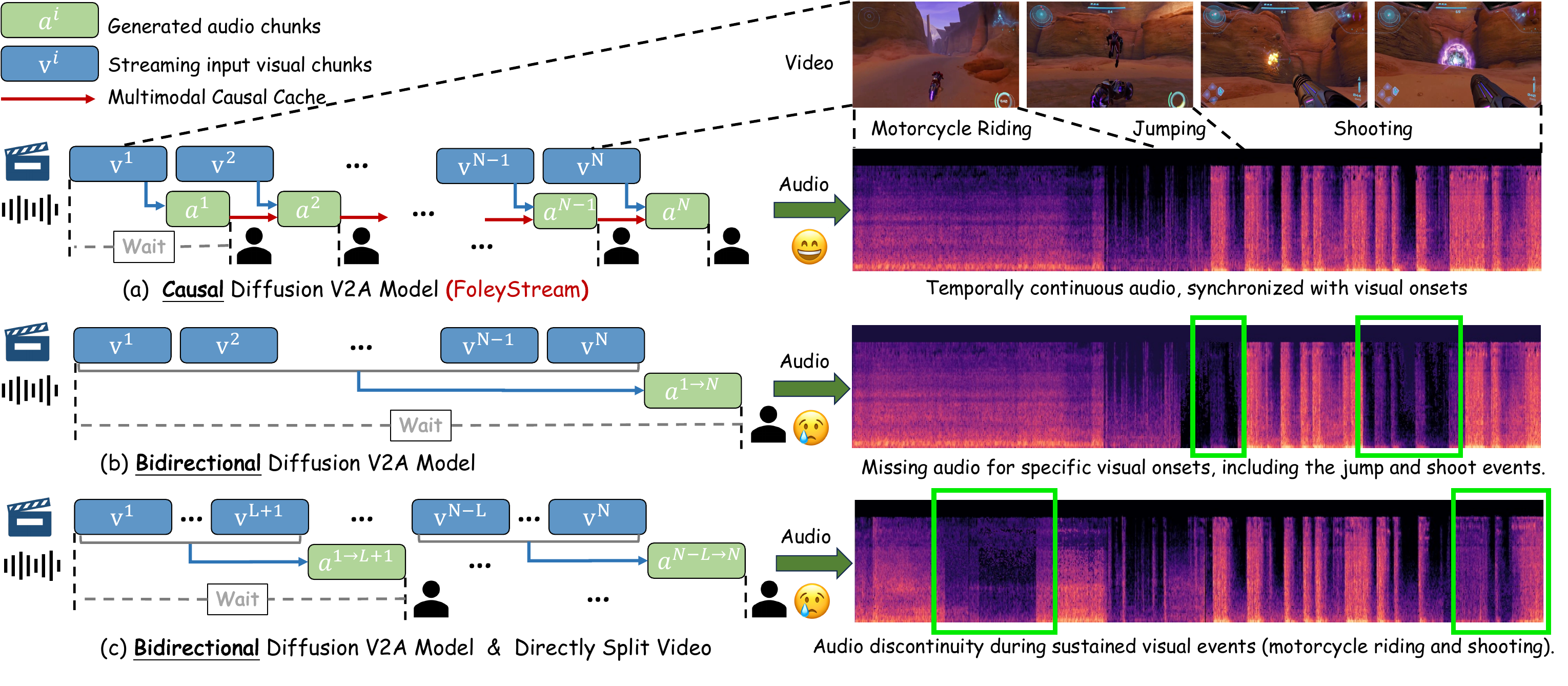}
    \captionof{figure}{Qualitative comparison of long video-to-audio generation between our causal model, FoleyStream (a), and a bidirectional baseline, HunyuanVideo-Foley~\cite{2025hunyuanfoley}. For the baseline, we use two strategies to generate audio for long videos: (b) direct full-sequence generation, which tends to miss specific visual onsets; and (c) segment-wise generation by explicitly splitting the video, which causes acoustic discontinuity during sustained events. In contrast, FoleyStream synthesizes audio chunks concurrently with visual inputs, yielding continuous and well-aligned audio.}
    \label{fig:teaser}
\end{strip}

 \begin{abstract}

Both audio and visual modalities are crucial for representing interactive real-world scenarios, with acoustic feedback (e.g., Foley sounds) providing essential cues about interactions and environmental states. For streaming video, the accompanying audio should be generated incrementally and synchronized with visual events. However, existing video-to-audio (V2A) models primarily perform offline synthesis using bidirectional diffusion conditioned on fully observed video clips. Extending them to streaming generation poses challenges: (1) designing causal architectures for multimodal V2A generation; (2) preserving generation quality through causal training; (3) maintaining and updating audiovisual caches for long-horizon coherence; and (4) aligning audio onsets and semantics with local visual events. In this paper, we propose FoleyStream, a chunk-level causal framework for real-time V2A generation. Through architectural restructuring and causal training, FoleyStream inherits the acoustic priors of existing bidirectional V2A models and learns to synthesize audio autoregressively. To maintain long-horizon coherence, we introduce Multi-Modal Caching with separate caches for audio and visual histories. At each autoregressive step, audio history for acoustic continuity and visual history for motion and event context are integrated through attention to guide audio generation, while the audio cache is refreshed using current visual input. We further introduce an Audio-Visual Alignment Loss to encourage semantic consistency and fine-grained temporal synchronization between generated audio and visual events. FoleyStream can also be integrated with existing causal video models. To facilitate seamless integration, we introduce a test-time scaling strategy within a dual-device asynchronous pipeline. It exploits FoleyStream’s speed advantage to convert otherwise idle GPU compute into perceptual quality gains without increasing end-to-end latency. Extensive experiments on long video benchmark show the effectiveness of FoleyStream compared to bidirectional V2A models. It also generalizes well to unseen real-world videos. Project page: \url{https://foleystream.github.io/}

\end{abstract}    
\section{Introduction}

Audio and vision provide complementary cues for perceiving and understanding the world. Vision captures the appearance and motion of a scene, while acoustic feedback, such as footsteps and impacts, conveys information about interactions and environmental states. Such Foley sounds are closely tied to visual events in both semantics and timing. For example, footstep sounds should match the rhythm of walking, while an impact sound should coincide with the moment of contact. For long video streams, these sounds should maintain acoustic continuity while remaining semantically and temporally aligned with visual events as actions progress and scenes change. Beyond human perception, synchronized audiovisual input can also benefit multimodal language models and embodied AI models in tasks such as scene understanding and event reasoning.

Recent video-to-audio (V2A) methods~\cite{cheng2025mmaudio,liuthinksound,2025hunyuanfoley,liu2025prismaudio,li2025dreamfoley} typically use bidirectional diffusion for offline synthesis from fully observed short videos (Fig.~\ref{fig:teaser}(b)). Applying them to streaming videos poses challenges: (1) Latency: The need to buffer sufficient visual context before audio generation delays acoustic feedback for incoming visual events. (2) Long-horizon consistency: Bidirectional attention captures context across a complete video, whereas streaming generation needs to retain relevant history across chunks. Generating audio chunks independently without preceding audiovisual context can introduce abrupt changes in sound characteristics and disrupt temporal consistency. This requires a memory mechanism that preserves both audio and visual history. Audio history supports acoustic continuity, while visual history provides action semantics and scene context for interpreting current events. For example, when a running machine is briefly occluded, a model relying only on the current visual input may incorrectly interrupt its ongoing sound. (3) Audiovisual alignment: In streaming settings, limited temporal context and chunk boundaries can obscure event semantics and onset cues. Learning to maintain semantic consistency and precise temporal synchronization is therefore crucial. 

In this paper, we propose FoleyStream, a causal framework for real-time V2A generation from streaming video chunks, as shown in Fig.~\ref{fig:teaser}(a). We first restructure the multimodal architecture of a pretrained bidirectional V2A model for causal generation by coordinating audiovisual attention, positional encoding, and temporal context aggregation. Specifically, we align audio and visual RoPE indices on a shared timeline and constrain both attention and temporal context aggregation to the current and preceding chunks. We also use chunk-dependent noise conditioning to distinguish historical audio from the current denoising target. To maintain long-horizon consistency, we introduce Multi-Modal Caching to preserve both audio and visual histories. These histories are integrated through attention to guide current audio generation. At each autoregressive step, we refresh the audio cache using current visual input, allowing historical audio representations to adapt to evolving visual content. To retain the pretrained acoustic priors, we first fine-tune the model for causal generation and apply consistency distillation to enable few-step inference. We then optimize the student through distribution matching with a bidirectional teacher and use self-rollout~\cite{huang2025self-forcing,yang2025longlive} to reduce the training-inference gap. We also introduce an Audio-Visual Alignment Loss to encourage semantic consistency and fine-grained temporal synchronization between generated Foley audio and visual events.

FoleyStream can also provide synchronized Foley audio for existing causal video models, which typically focus on visual content alone. To enable real-time deployment, we design a dual-device asynchronous pipeline that runs video and audio generation concurrently. While the video model generates the next chunk, FoleyStream synthesizes audio for the current visual chunk. However, the audio branch runs substantially faster than the visual branch (e.g., approximately $8\times$), leaving its device idle while waiting for the next visual chunk. We therefore introduce a test-time scaling strategy that uses this otherwise idle compute to improve audio quality. During each video-generation interval, FoleyStream generates multiple causally consistent Foley candidates in parallel and selects the best candidate using an audiovisual consistency reward. This improves perceptual quality without increasing end-to-end latency. Extensive experiments on long-video benchmarks demonstrate that FoleyStream improves audiovisual alignment and long-horizon acoustic consistency compared with bidirectional V2A models. It also generalizes well to unseen long videos from real-world scenarios. The main contributions are summarized as follows:

\begin{itemize}
    \item We propose FoleyStream, a causal V2A framework for streaming videos. Through systematic architectural restructuring and causal training, we enable chunk-level autoregressive generation while retaining the acoustic priors of pretrained bidirectional V2A models.

    \item To maintain long-horizon consistency, we propose Multi-Modal Caching to preserve and update complementary audio and visual histories across chunks.

    \item To improve audiovisual alignment, we introduce an Audio-Visual Alignment Loss that encourages semantic consistency and fine-grained temporal synchronization.

    \item To integrate FoleyStream with visual-only causal video models, we introduce a test-time scaling strategy within a dual-device asynchronous pipeline, converting idle compute into perceptual quality gains without increasing end-to-end latency.

    \item Extensive experiments on long-video benchmarks demonstrate the effectiveness and generalization ability of FoleyStream.
\end{itemize}

\section{Related Work}

\noindent\textbf{Causal video generation.}
Long video generation has attracted growing research interest in recent years. Teacher forcing, a pioneering approach to autoregressive training, conditions next-step prediction on ground-truth history. Extending this principle, Diffusion Forcing~\cite{chen2024diffusionforcing} introduces independently sampled noise levels across frames, enabling denoising conditioned on noisy history and flexible autoregressive sampling. CausVid~\cite{causvid} uses asymmetric distribution matching distillation to enable few-step generation. To better match autoregressive inference, Self-Forcing~\cite{huang2025self-forcing} performs self-rollout during training by conditioning on the model's own generated history. Causal Forcing~\cite{zhu2026causal} uses an autoregressive teacher for ODE distillation to bridge the teacher-student architectural gap, followed by distribution matching with self-rollout. To efficiently retain long-range context, FramePack~\cite{zhang2025packing} and FAR~\cite{2025far} compress historical visual representations. LongLive~\cite{yang2025longlive} combines KV recaching, short-window attention, and frame sinks to support prompt transitions and long-horizon consistency, while MemFlow~\cite{ji2025memflow} uses adaptive memory retrieval and selective activation to preserve relevant historical information. While these methods primarily focus on visual generation, FoleyStream enables streaming audio generation through multimodal architectural restructuring and causal training. To support real-time audiovisual generation, we also integrate FoleyStream with causal video models through a dual-device asynchronous pipeline and propose a test-time scaling strategy that uses idle compute to improve audio quality without increasing end-to-end latency.

\noindent\textbf{Video-to-audio models.} Early RNN-based~\cite{zhou2018visual} and autoregressive Transformer-based~\cite{iashin2021taming,sheffer2023hear} approaches made foundational contributions to V2A generation. Recently, diffusion-based methods have achieved substantial improvements in audio quality and audiovisual alignment, gradually becoming the dominant paradigm. T2AV~\cite{2024t2av} and FoleyCrafter~\cite{zhang2026foleycrafter} incorporate visual conditions into pretrained text-to-audio models. Diff-Foley~\cite{luo2023difffoley} uses contrastive audiovisual pretraining to learn aligned features for latent diffusion, while Frieren~\cite{wang2024frieren} employs rectified flow matching for efficient audio synthesis. MMAudio~\cite{cheng2025mmaudio}, HunyuanVideo-Foley~\cite{2025hunyuanfoley}, and Kling-Foley~\cite{wang2025klingfoley} adopt multimodal diffusion transformers to model interactions among audio, video, and text. They combine high-level visual semantics from CLIP-like encoders~\cite{radford2021learning,tschannen2025siglip} with synchronization features from Synchformer~\cite{iashin2024synchformer} to guide audio generation. ThinkSound~\cite{liuthinksound} and PrismAudio~\cite{liu2025prismaudio} incorporate multimodal reasoning to improve semantic and temporal alignment. V-AURA~\cite{viertola2025temporally} explores autoregressive generation of discrete audio tokens. Despite these advances, existing work primarily focuses on offline synthesis from fully observed video clips. SoundReactor~\cite{saito2025soundreactor} enables frame-level online V2A generation using a causal transformer with a diffusion head. However, it is trained with ground-truth audio history, creating a mismatch with autoregressive inference that may lead to error accumulation over long streams. FoleyStream inherits the acoustic priors of a pretrained bidirectional V2A model and uses self-rollout training to reduce this mismatch. In addition, its Multi-Modal Caching mechanism guides long-horizon audio generation using audio history to maintain acoustic continuity and visual history to provide motion and event context. We also introduce an Audio-Visual Alignment Loss to promote semantic consistency and precise temporal synchronization with visual events. 
% 这里related是我们做长audio生成的贡献

\begin{figure*}[t]
	\centering
    	% \vspace{-5mm}
	\includegraphics[width=1.0\textwidth]{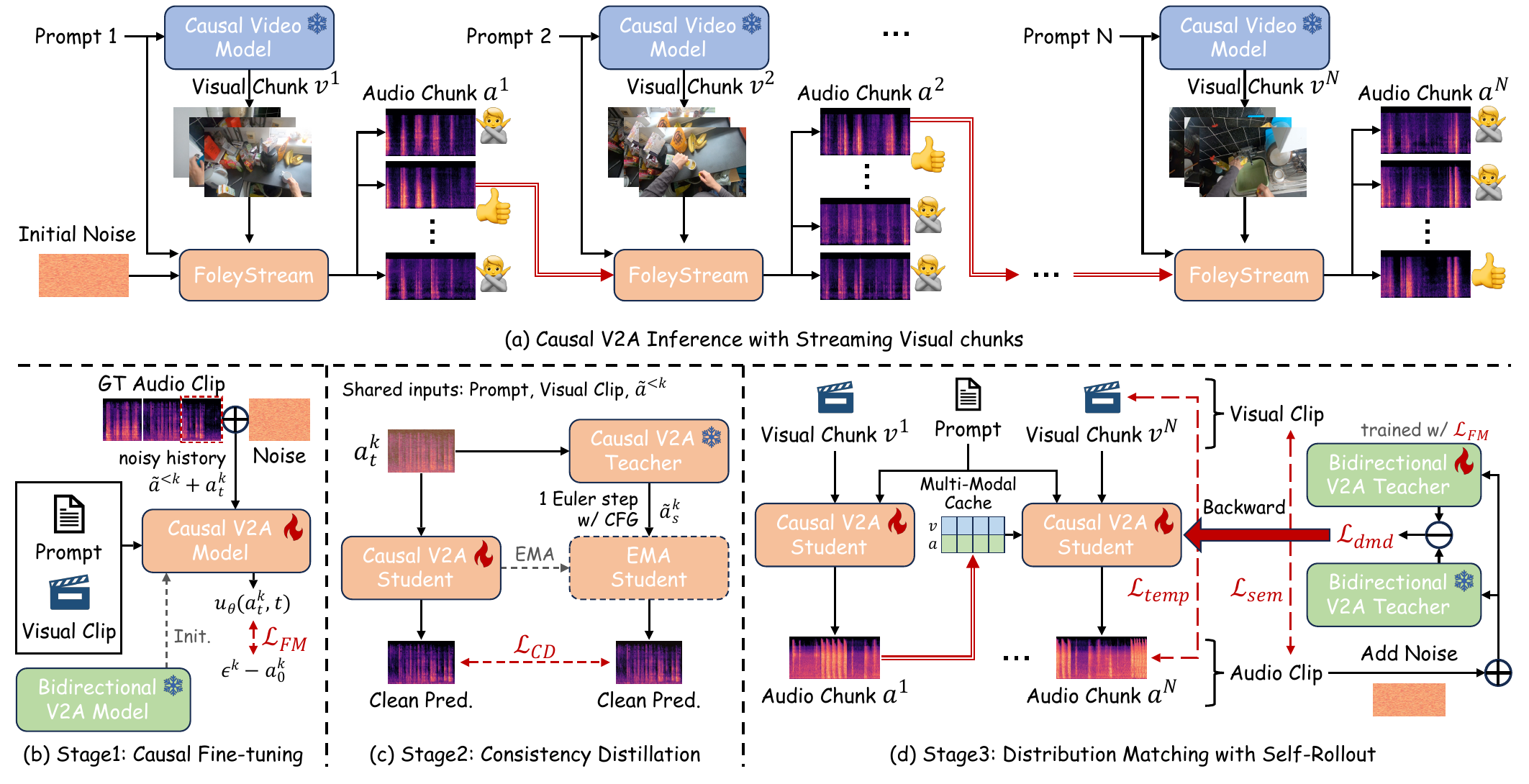}
	\caption{Overview of the FoleyStream framework. (a) A dual-device asynchronous pipeline integrates FoleyStream with causal video models for streaming audiovisual generation. Test-time scaling exploits computational slack of causal V2A generation to improve audio quality. We train FoleyStream in three stages: (b) causal fine-tuning, (c) consistency distillation, and (d) distribution matching with self-rollout and the proposed Audio-Visual Alignment Loss.}
	\label{fig:pipeline}
	% \vspace{-8mm}
\end{figure*}

\section{Method}
\subsection{Limitations of Offline V2A for Streaming Video}

\noindent\textbf{Generation paradigm.}
Existing video-to-audio (V2A) models~\cite{cheng2025mmaudio,liuthinksound,2025hunyuanfoley,zhang2026foleycrafter} typically use bidirectional attention to synthesize audio conditioned on fully observed video clips. For streaming video, waiting for a complete visual window delays acoustic feedback. Processing shorter windows independently reduces this delay but provides less temporal context than the models receive during training. Without preceding audiovisual history, partial observations can obscure event semantics, and independently generated audio segments may exhibit discontinuities at their boundaries. Retaining audiovisual context across windows can help preserve continuity, but introduces additional computation under full bidirectional attention. The retained history needs to be processed again alongside new inputs, requiring repeated computation of historical features and their KV states. These limitations motivate a causal V2A framework that generates audio incrementally from available visual input, efficiently reuses audiovisual history, and maintains acoustic continuity as visual events evolve.

\noindent\textbf{Audio-visual alignment.}
Streaming V2A generation requires audiovisual alignment under limited temporal context. At each autoregressive step, audio generation relies on the current visual chunk and preceding audiovisual history, while cues for interpreting an event may span chunk boundaries. We consider two complementary dimensions of alignment: temporal and semantic. Temporal alignment requires sound onsets to coincide with the corresponding visual events, such as action onsets and contact moments. Semantic alignment requires sound identity and acoustic characteristics to match the observed actions, objects, and scene context. For example, a hammer may approach an object in one chunk and strike it in the next. The impact sound should coincide with contact and reflect the struck material, such as wood or metal. These constraints motivate explicit supervision for semantic consistency across the generated clip and temporal synchronization within each chunk.

\subsection{Overview}
We introduce FoleyStream, a causal framework for real-time V2A generation from streaming videos, as illustrated in Fig.~\ref{fig:pipeline}. We restructure the multimodal architecture of a pretrained bidirectional V2A model for causal generation and preserve its acoustic priors through causal training. To maintain long-horizon consistency, we introduce Multi-Modal Caching with separate audio and visual caches. The audio cache supports acoustic continuity, while the visual cache retains preceding motion and interaction cues that may be absent from the current visual input. We refresh the audio cache using the current visual input at each autoregressive step. FoleyStream attends to both caches to generate audio once each short visual chunk becomes available, without waiting for subsequent chunks. We also introduce an Audio-Visual Alignment Loss to encourage semantic consistency across the generated clip and fine-grained temporal synchronization within each chunk. To integrate FoleyStream with causal video models, we design a dual-device asynchronous pipeline that runs video and audio generation concurrently. Within this pipeline, we introduce a test-time scaling strategy that exploits the speed advantage of V2A inference to convert idle compute into perceptual quality gains without increasing end-to-end latency.

\subsection{Causal V2A Architecture}

\noindent\textbf{Multimodal architectural restructuring.}
Starting from a pretrained bidirectional V2A model, we coordinate audiovisual attention, positional encoding, and temporal context aggregation to enable chunk-level causal generation. This requires consistent temporal boundaries across audio and visual streams with different temporal resolutions. Specifically, we apply chunk-level masks to audio self-attention and joint audiovisual attention, restricting generation to the current visual input and preceding audiovisual history while retaining bidirectional interactions within each chunk. We align audio and visual RoPE indices on a shared timeline to preserve their temporal correspondence. For local temporal aggregation, we retain context from the preceding chunk while removing dependencies on subsequent chunks, preserving continuity across chunk boundaries without accessing future inputs. We further use chunk-dependent noise conditioning to distinguish historical audio from the current denoising target and map this conditioning to visual tokens according to their temporal correspondence with audio tokens.

\noindent\textbf{Streaming visual encoding and audio decoding.} FoleyStream extracts semantic and synchronization features for each incoming video chunk using only current and past frames. SigLIP~\cite{tschannen2025siglip} encodes each frame independently to capture scene semantics. Synchformer~\cite{iashin2024synchformer} extracts timing cues from three overlapping video segments that together span 1.28 seconds. This window covers the current one-second chunk and the final 0.28 seconds of the preceding chunk, allowing Synchformer to capture motion across the boundary. The convolutional DAC-VAE decoder~\cite{2025hunyuanfoley} uses both preceding and subsequent audio latents to reconstruct each waveform sample. When a chunk is decoded in isolation, its final 0.1 seconds lack sufficient context from subsequent latents, which can create a discontinuity at the boundary. We decode each new chunk together with the preceding one and hold back the final 0.12 seconds of the new chunk. The next chunk supplies the missing context, allowing us to emit the remaining audio with a decoder output delay of 0.12 seconds. We observe that the streamed waveform matches the waveform obtained from whole-clip decoding.

\begin{figure}[!t]
	\centering
    	% \vspace{-5mm}
	\includegraphics[width=0.9\linewidth]{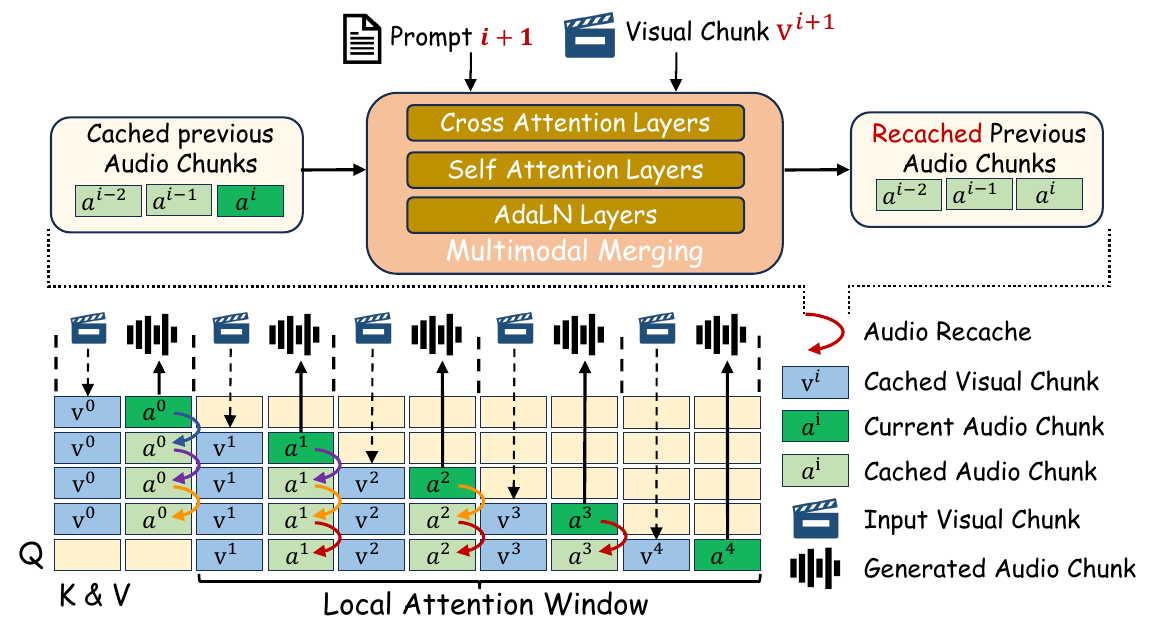}
	\caption{Illustration of the Multi-Modal Caching mechanism.}
	\label{fig:kvcache}
	% \vspace{-5mm}
\end{figure}

\noindent\textbf{Multi-Modal Caching.}
To maintain long-horizon consistency, we introduce Multi-Modal Caching with separate audio and visual caches, as illustrated in Fig.~\ref{fig:kvcache}. Audio history preserves acoustic continuity and established sound characteristics, while visual history retains preceding motion and interaction cues that may be absent from the current visual input. These complementary histories help distinguish the continuation of an ongoing event from the onset of a different event. At each autoregressive step, attention integrates both cached histories with the current visual input to guide audio generation. We refresh the audio cache using the current visual input, allowing historical audio representations to adapt to the evolving visual content. Both caches retain the most recent $L$ historical chunks, evicting the oldest entries as new chunks are added. We use $L=5$ in our experiments. FoleyStream generates audio once each short visual chunk becomes available, using the cached audiovisual histories without waiting for subsequent chunks. This provides a longer temporal context for efficient streaming generation without recomputing the entire audiovisual history.

% Both caches operate over a rolling window of the most recent $L$ chunks, evicting the oldest entries as new chunks are added. 

\subsection{Causal V2A Training}
We progressively transfer pretrained acoustic priors to a few-step causal model and reduce the training-inference gap through three stages~\cite{zhao2026causal}: causal fine-tuning, consistency distillation, and distribution matching with self-rollout.

\noindent\textbf{Causal fine-tuning.}
We initialize the causal model with pretrained bidirectional weights and fine-tune it through chunk-wise flow matching. For each training sample, we select an audio chunk $k$ and construct its noisy latent as $a_t^k=(1-t)a_0^k+t\epsilon^k$. The model conditions on preceding audio history, current and preceding visual chunks, and the text prompt. We supervise only the selected audio chunk using
\begin{equation}
\mathcal{L}_{\mathrm{FM}}
=
\mathbb{E}
\left[
\left\|
u_\theta(a_t^k,t)
-
(\epsilon^k-a_0^k)
\right\|_2^2
\right],
\end{equation}
where $a_0^k$ is the clean audio latent, $\epsilon^k \sim \mathcal{N}(0,\mathbf{I})$, and $t \in [0,1]$ is the normalized noise level. $u_\theta$ denotes the conditional velocity predictor. We perturb the ground-truth audio history with noise and provide the corresponding noise-level conditioning to improve robustness to imperfect historical inputs. We also randomly remove audio history from a subset of training samples, encouraging generation from visual and text conditions when acoustic history is unavailable.

\noindent\textbf{Consistency distillation and distribution matching.} To enable real-time generation, we further apply consistency distillation to obtain a few-step causal model. We initialize the student and a frozen teacher from the same fine-tuned multi-step causal model. Given a noisy audio chunk $a_t^k$, the teacher takes one Euler step with classifier-free guidance to an adjacent lower noise level $s<t$, yielding $\widetilde{a}_s^k$. We maintain an exponential moving average (EMA) model of the student to predict clean audio from $\widetilde{a}_s^k$. Parameter averaging reduces fluctuations in these predictions, providing stable supervision throughout training. We enforce consistency between the clean-audio prediction of the student at $t$ and that of the EMA model at $s$:
\begin{equation}
\begin{aligned}
\mathcal{L}_{\mathrm{CD}}
=\mathbb{E}\Big[
\big\|&
a_t^k-t\,u_\theta(a_t^k,t)
-\big[
\widetilde{a}_s^k-s\,u_{\bar{\theta}}(\widetilde{a}_s^k,s)
\big]
\big\|_2^2
\Big],
\end{aligned}
\end{equation}
where $\bar{\theta}$ denotes the EMA parameters, updated through parameter averaging after each student update. Gradients are propagated only through the student prediction. The teacher, student, and EMA model share the same perturbed audio history during consistency training. Classifier-free guidance is distilled into the student, avoiding separate conditional and unconditional evaluations at inference and improving efficiency.

To better align the resulting few-step student with pretrained acoustic priors, we then apply distribution matching~\cite{yin2024dmd2}. The original pretrained bidirectional model serves as a frozen teacher, while a trainable auxiliary model learns the student distribution through flow matching. The difference between their denoised predictions on the same noisy student-generated audio guides the student update. In addition, we perform self-rollout~\cite{huang2025self-forcing,yang2025longlive} during training, conditioning each audio chunk on the available visual context and the student's own generated audio history. This exposes the student to the evolving audiovisual history supplied by Multi-Modal Caching at inference, reducing the training-inference gap and mitigating error accumulation. The proposed Audio-Visual Alignment Loss is jointly applied during this stage.

\subsection{Audio-Visual Alignment}
Distribution matching encourages the student to reproduce the teacher's audio distribution, but does not explicitly supervise the timing and semantics of individual visual events. For each chunk, limited temporal context can obscure event semantics and onset cues, particularly when events span chunk boundaries. We therefore introduce an Audio-Visual Alignment Loss that complements distribution matching with semantic and temporal supervision.

\noindent\textbf{Semantic alignment.}
We use ImageBind~\cite{girdhar2023imagebind} to encourage semantic consistency between the generated audio and the visual content. Specifically, we compute the IB-Score between the complete generated training clip and its corresponding video frames. We define the semantic loss $\mathcal{L}_{\mathrm{sem}}$ as the negative IB-Score, encouraging the generated sounds to match the actions, objects, and overall scene context.

\noindent\textbf{Temporal alignment.}
We supervise temporal alignment by estimating the offset between generated audio and the corresponding visual events. Synchformer~\cite{iashin2024synchformer} formulates offset prediction as classification over 21 discrete offsets from $-2$ to $+2$ seconds, with a spacing of $200$ ms. However, the classification objective does not explicitly encode the temporal distance between offset categories, making it less directly suited to penalizing the magnitude of synchronization errors during generation. We replace the classification head with a regression head and fine-tune it to predict continuous temporal offsets. We sample temporal offsets within $[-0.5, 0.5]$ seconds, ensuring that the paired one-second windows retain at least $0.5$ seconds of temporal overlap. The sampled offsets are normalized to $[-1,1]$ to serve as regression labels. During distribution-matching training, we apply this predictor to each generated audio chunk and its corresponding visual input. The temporal loss $\mathcal{L}_{\mathrm{temp}}$ penalizes the deviation of the predicted offset from zero, providing continuous supervision for local audiovisual synchronization. Together, the semantic and temporal losses encourage scene-consistent Foley audio with accurately timed acoustic events.

\subsection{Test-Time Scaling}
Existing causal video models primarily focus on visual generation and overlook the accompanying audio. FoleyStream can also complement these models by generating synchronized audio for each visual chunk. To support real-time audiovisual streaming, we design a dual-device asynchronous pipeline that runs video and audio generation concurrently. Once a visual chunk $v^k$ becomes available, FoleyStream generates the corresponding audio while the video model produces the next visual chunk. We observe that V2A inference is substantially faster than video generation (approximately $8\times$ in our setup), leaving the audio branch idle while waiting for the next visual chunk. We exploit this runtime imbalance through a test-time scaling strategy that uses the otherwise idle compute to generate and rank multiple audio candidates. Specifically, for each visual chunk $v^k$, FoleyStream generates $M$ audio candidates $\{a_m^k\}_{m=1}^{M}$ in parallel using independent noise samples. All candidates are conditioned on the same current visual input and cached audiovisual history. We use $M=4$ to balance generation quality and computational cost. We rank the candidates using a reward that combines semantic similarity and temporal synchronization:
\begin{equation}
\mathcal{R}(v^k,a_m^k)
=
\frac{1}{2}
\left[
\mathcal{S}_{\mathrm{IB}}(v^k,a_m^k)
+
1-\Delta\widetilde{T}(v^k,a_m^k)
\right],
\end{equation}
where $\mathcal{S}_{\mathrm{IB}}$ is the ImageBind similarity score and $\Delta\widetilde{T}\in[0,1]$ is the magnitude of the normalized temporal offset. A smaller offset therefore contributes a higher synchronization reward. We select the highest-scoring candidate:
\begin{equation}
m^\star
=
\arg\max_{m}
\mathcal{R}(v^k,a_m^k),
\qquad
a_\star^k=a_{m^\star}^k.
\end{equation}
The selected candidate is emitted and becomes part of the audio history for subsequent generation.

\begin{table*}[t]
\small
% \vspace{-3mm}
\caption{Quantitative results on our long-video benchmark. ITS denotes inference-time scaling.}
\centering
\label{tab:compare_long}
\resizebox{0.9\textwidth}{!}{
\begin{tabular}{lcccccccccc}
\toprule
\multirow{2}{*}{Method} & \multicolumn{1}{c}{Audio Quality} & \multicolumn{1}{c}{Semantic Consis.} & \multicolumn{1}{c}{Temporal Align.} & \multicolumn{1}{c}{Text-Audio} & \multicolumn{3}{c}{Human Evaluation} &
\multicolumn{2}{c}{Runtime} \\
\cmidrule(lr){2-2} \cmidrule(lr){3-3} \cmidrule(lr){4-4} \cmidrule(lr){5-5} \cmidrule(lr){6-8} \cmidrule(lr){9-10} 
  &IS $\uparrow$ &IB-Score $\uparrow$ & DeSync $\downarrow$ &CLAP $\uparrow$ & MOS-Q $\uparrow$ & MOS-S $\uparrow$ &  MOS-T  $\uparrow$ & Params. & Time \\ %& Memory(G) \\
\midrule
MMAudio-L~\cite{cheng2025mmaudio}& 17.19 & 0.30 & 0.51 & 0.23 & 3.28$\pm$0.91 & 3.04$\pm$0.79 & 3.15$\pm$0.85 & 1.03B & 3.2s  \\
ThinkSound (w/ CoT)~\cite{liuthinksound}& 11.83 & 0.26 & 0.57 & 0.19 & 3.02$\pm$0.85 & 3.32$\pm$0.74 & 3.26$\pm$0.80 & 1.3B & 2.8s  \\
HunyuanVideo-Foley~\cite{2025hunyuanfoley} & 15.06 & 0.34 & 0.55 & 0.22 & 3.42$\pm$0.97 & 3.65$\pm$0.81 & 3.54$\pm$0.83 & 5.31B & 15.1s  \\
\bottomrule
Ours (w/o ITS)& 16.81  & 0.37 & 0.47 & 0.24 & 4.07$\pm$0.94 & 4.28$\pm$0.63 & 4.21$\pm$0.73 & 5.31B & 3.8s  \\
Ours (w/ ITS) & \textbf{17.35}  & \textbf{0.38} & \textbf{0.45} & \textbf{0.25} & \textbf{4.15$\pm$0.88} & \textbf{4.37$\pm$0.68} & \textbf{4.30$\pm$0.71} & 5.31B & 15.2s  \\
\bottomrule
\end{tabular}
}
% \vspace{-3mm}
\end{table*}

\begin{figure*}[t]
	\centering
    	% \vspace{-5mm}
	\includegraphics[width=0.95\textwidth]{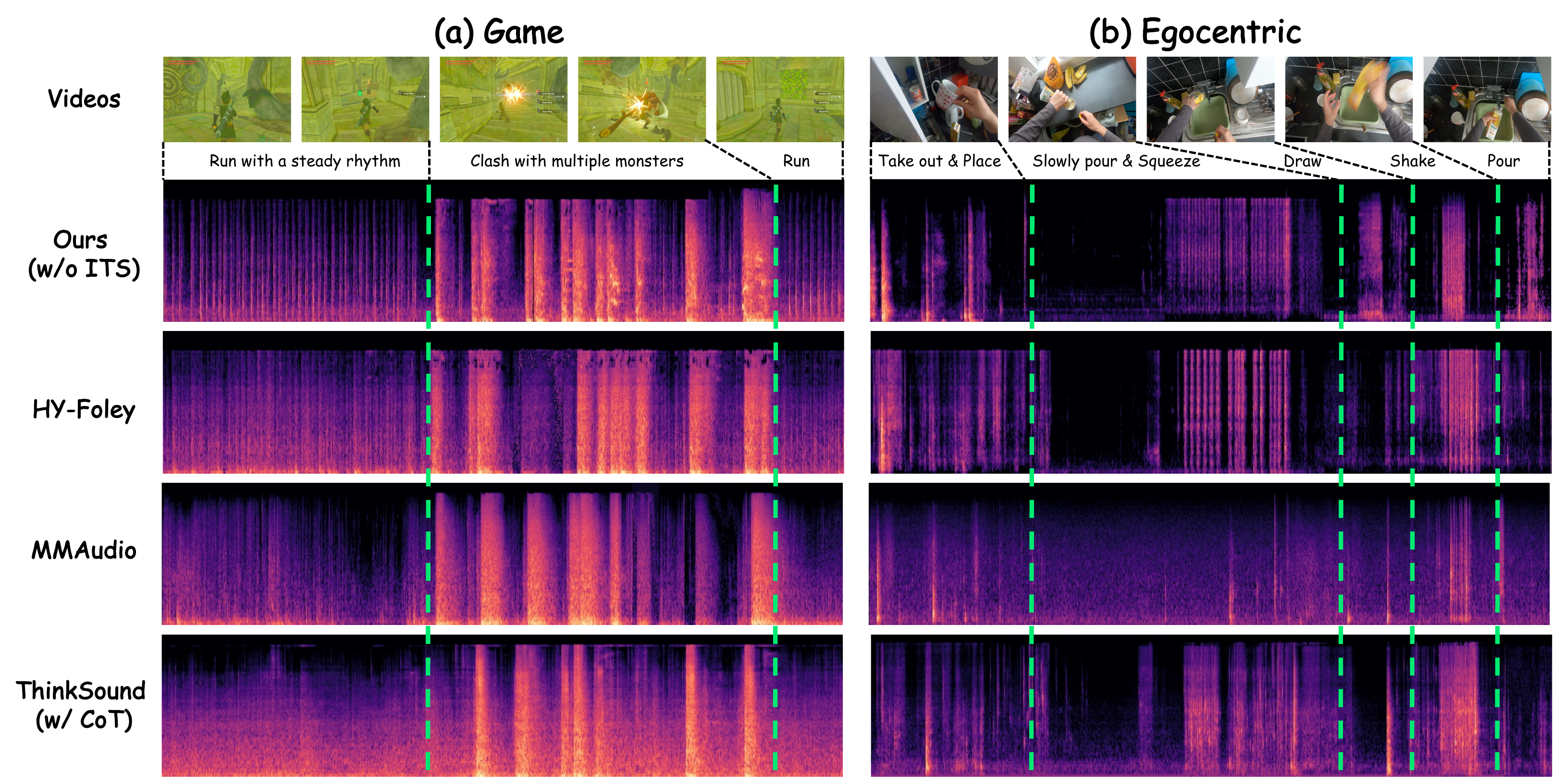}
	\caption{Qualitative comparison with V2A models on 30-second real-world videos.}
	\label{fig:with_real}
	% \vspace{-5mm}
\end{figure*}

\begin{table*}[t]
\small
\caption{Ablation study on FoleyStream components.}
\centering
\label{tab:ablation}
\resizebox{0.9\textwidth}{!}{
\begin{tabular}{lccccccc}
\toprule
\multirow{2}{*}{Method} & \multicolumn{1}{c}{Audio Quality} & \multicolumn{1}{c}{Semantic Consis.} & \multicolumn{1}{c}{Temporal Align.} & \multicolumn{1}{c}{Text-Audio} & \multicolumn{3}{c}{Human Evaluation} \\
\cmidrule(lr){2-2} \cmidrule(lr){3-3} \cmidrule(lr){4-4} \cmidrule(lr){5-5} \cmidrule(lr){6-8}
  &IS $\uparrow$ &IB-Score $\uparrow$ & DeSync $\downarrow$ &CLAP $\uparrow$ & MOS-Q $\uparrow$ & MOS-S $\uparrow$ & MOS-T $\uparrow$ \\
\midrule
% HY-Foley & xx & xx & xx & xx& xx & xx & xx\ \\
w/o MMCache& 15.97 & 0.34 & 0.53 & 0.22 & 3.73$\pm$0.81 & 3.77$\pm$0.64 & 3.68$\pm$0.74  \\
w/o $\mathcal{L}_{sem}$& 16.24 & 0.35 & 0.49 & 0.23 & 3.95$\pm$0.86 & 4.15$\pm$0.69 & 4.09$\pm$0.78  \\
w/o $\mathcal{L}_{temp}$& 15.85 & 0.36 & 0.51 & 0.23 & 3.81$\pm$0.81 & 4.02$\pm$0.61 & 4.03$\pm$0.82 \\
% w/o ITS & 16.81  & 0.37 & 0.47 & 0.24 \\
Ours & \textbf{17.35}  & \textbf{0.38} & \textbf{0.45} & \textbf{0.25} & \textbf{4.15$\pm$0.88} & \textbf{4.37$\pm$0.68} & \textbf{4.30$\pm$0.71} \\
\bottomrule
\end{tabular}
}
	% \vspace{-5mm}

\end{table*}

\begin{figure*}
        \centering
        \includegraphics[width=0.9\textwidth]{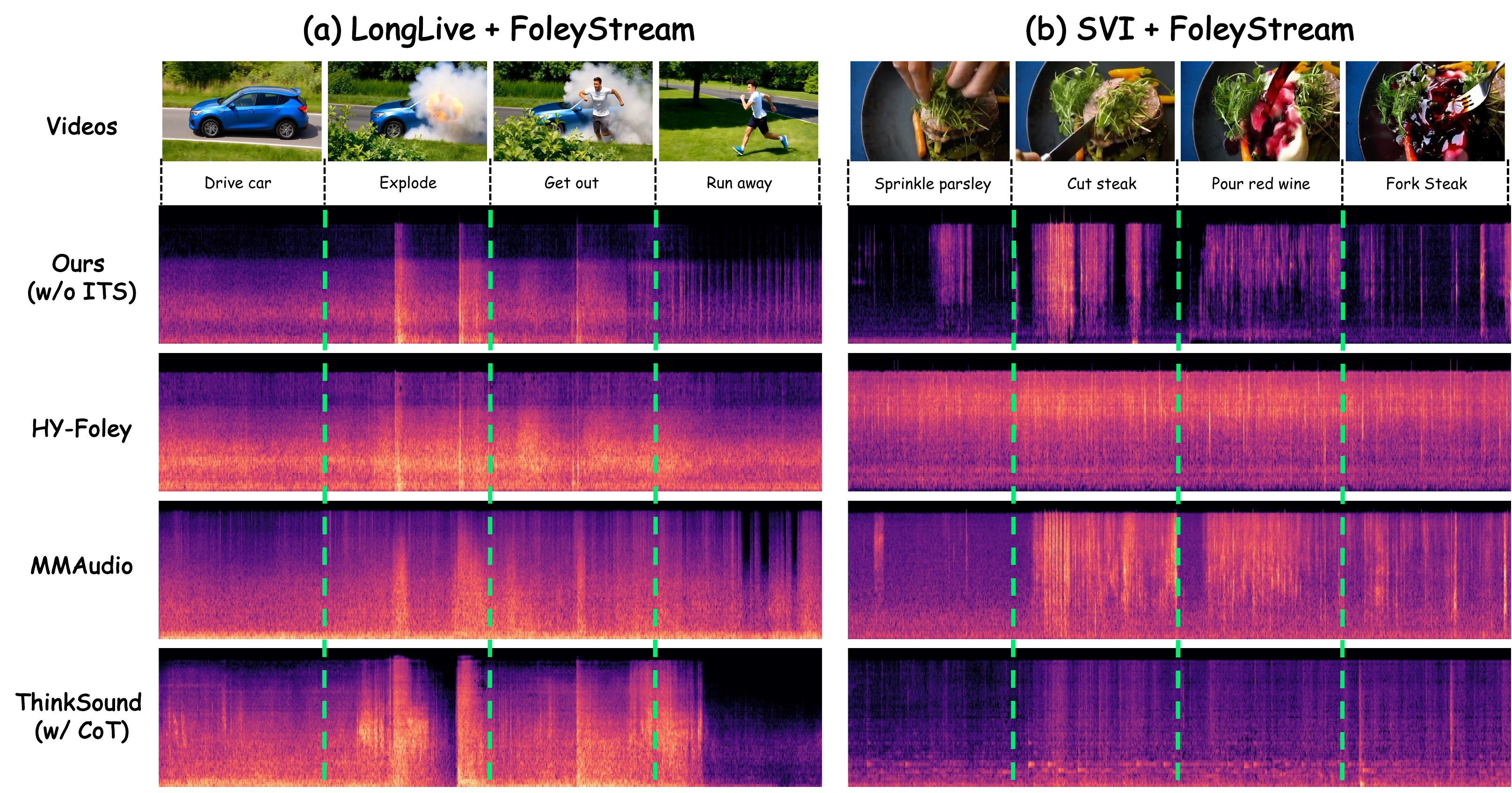}
	\caption{Qualitative comparison of V2A models integrated into two causal world model pipelines: LongLive~\cite{yang2025longlive} (left) and SVI~\cite{2025svi} (right).}
        \label{fig:with_gen}
\end{figure*}

\section{Experiments}

\subsection{Implementation Details}

\noindent\textbf{Training Details.}
FoleyStream is built on the pretrained multimodal diffusion transformer of HunyuanVideo-Foley~\cite{2025hunyuanfoley}. We train on 100K audio-video pairs with text descriptions from VGGSound~\cite{chen2020vggsound}. Video inputs are processed at 24 fps, and audio is sampled at 48 kHz. We use DAC-VAE~\cite{2025hunyuanfoley} to encode audio into 128-dimensional latent vectors at 50 Hz. Each audio chunk contains 50 latent vectors, corresponding to one second of audio, and each training sequence comprises eight chunks. We restructure the pretrained multimodal architecture for causal generation and train the model in three stages. First, we perform causal fine-tuning through chunk-wise flow matching for 50K iterations at a learning rate of $2\times10^{-5}$. Second, we apply consistency distillation for 20K iterations at a learning rate of $1\times10^{-5}$, initializing both the student and the frozen causal teacher from the first stage. We use a noise schedule with 48 timesteps, a teacher guidance scale of 4.5, and an EMA decay of 0.99. Third, we optimize the distilled student through distribution matching with self-rollout for 20K iterations. The original bidirectional model serves as the frozen teacher, while a trainable bidirectional auxiliary model estimates the distribution of student-generated audio. The learning rates are $2\times10^{-5}$ for the student and $1\times10^{-5}$ for the auxiliary model. The auxiliary model is updated at every iteration through flow matching, while the student is updated once every five iterations using distribution matching and the proposed Audio-Visual Alignment Loss. We set the weight of distribution matching loss (DMD2~\cite{yin2024dmd2}) to 1.0 and those of $\mathcal{L}_{\mathrm{sem}}$ and $\mathcal{L}_{\mathrm{temp}}$ to 0.1 each.

\noindent\textbf{Inference Details.} During streaming inference, FoleyStream uses four denoising steps per audio chunk without separate classifier-free guidance evaluations. Like chunk-based causal video models, it begins audio generation once the first visual chunk becomes available. As subsequent chunks arrive, it reuses cached audiovisual history to sustain real-time audio generation after the initial buffering period.

\noindent\textbf{Synchformer.}
We adapt Synchformer~\cite{iashin2024synchformer} for continuous offset regression by replacing its classification head with a three-layer MLP. We construct training pairs from synchronized recordings using one-second audiovisual windows with audio offsets sampled within $[-0.5,0.5]$ seconds. These offsets are normalized to $[-1,1]$ to serve as regression labels. We fine-tune the predictor for 6K iterations at a learning rate of $2\times10^{-6}$.

\noindent\textbf{Evaluation.} % remove vggsound results
We evaluate FoleyStream on 200 YouTube videos ranging from 30 to 60 seconds. The videos cover gaming, indoor, and outdoor scenarios and contain multiple visual events.
Following HunyuanVideo-Foley, we report four metrics: IS for audio quality, IB-Score for audiovisual semantic alignment~\cite{girdhar2023imagebind}, DeSync for temporal alignment~\cite{iashin2024synchformer}, and CLAP for text–audio alignment~\cite{2023clap}. To simulate the generation process with streaming videos, we split the video into visual chunks and input each chunk sequentially into our model.

\subsection{Comparison with Bidirectional V2A Models}
\noindent\textbf{Quantitative comparison.} We compare FoleyStream with three bidirectional V2A models on our long-video benchmark (Tab.~\ref{tab:compare_long}). Even without test-time scaling, FoleyStream outperforms all three baselines in IB-Score and DeSync. Test-time scaling further improves both scores. Furthermore, we evaluate the efficiency of the models in terms of parameters and latency within the long video setting. With a 4-step generation, FoleyStream achieves lower latency compared to the bidirectional baseline HunyuanVideo-Foley, which typically requires a higher number of denoising steps (\textit{e.g.,} 50). The causal structure processes the entire sequence through a sliding local attention window, effectively mitigating computational overhead, especially for long video sequences. While the model exhibits increased latency when using ITS, this is less of a concern in practical applications involving visual world models. In such scenarios, the two models typically run in parallel on separate devices. 

\noindent\textbf{Qualitative comparison.} Fig.~\ref{fig:with_real} provides a qualitative comparison of audio spectrograms across different methods. FoleyStream exhibits sharp vertical transients that align closely with visual onsets, as indicated by the dashed lines. In contrast, HunyuanVideo-Foley and MMAudio show spectral smearing, which can lead to misaligned timing and muffled acoustic profiles. In scenarios with dense visual events, FoleyStream generates richer sequences of closely spaced transients and sustained broadband components, which correspond to more complete and action-consistent Foley sound. Furthermore, FoleyStream mitigates spectral leakage during silent intervals, resulting in a cleaner acoustic profile compared to ThinkSound. We provide demonstrations of FoleyStream integrated with causal video models and applied to long real-world videos in the supplementary material.

\begin{figure}
        \centering
        \includegraphics[width=1.0\linewidth]{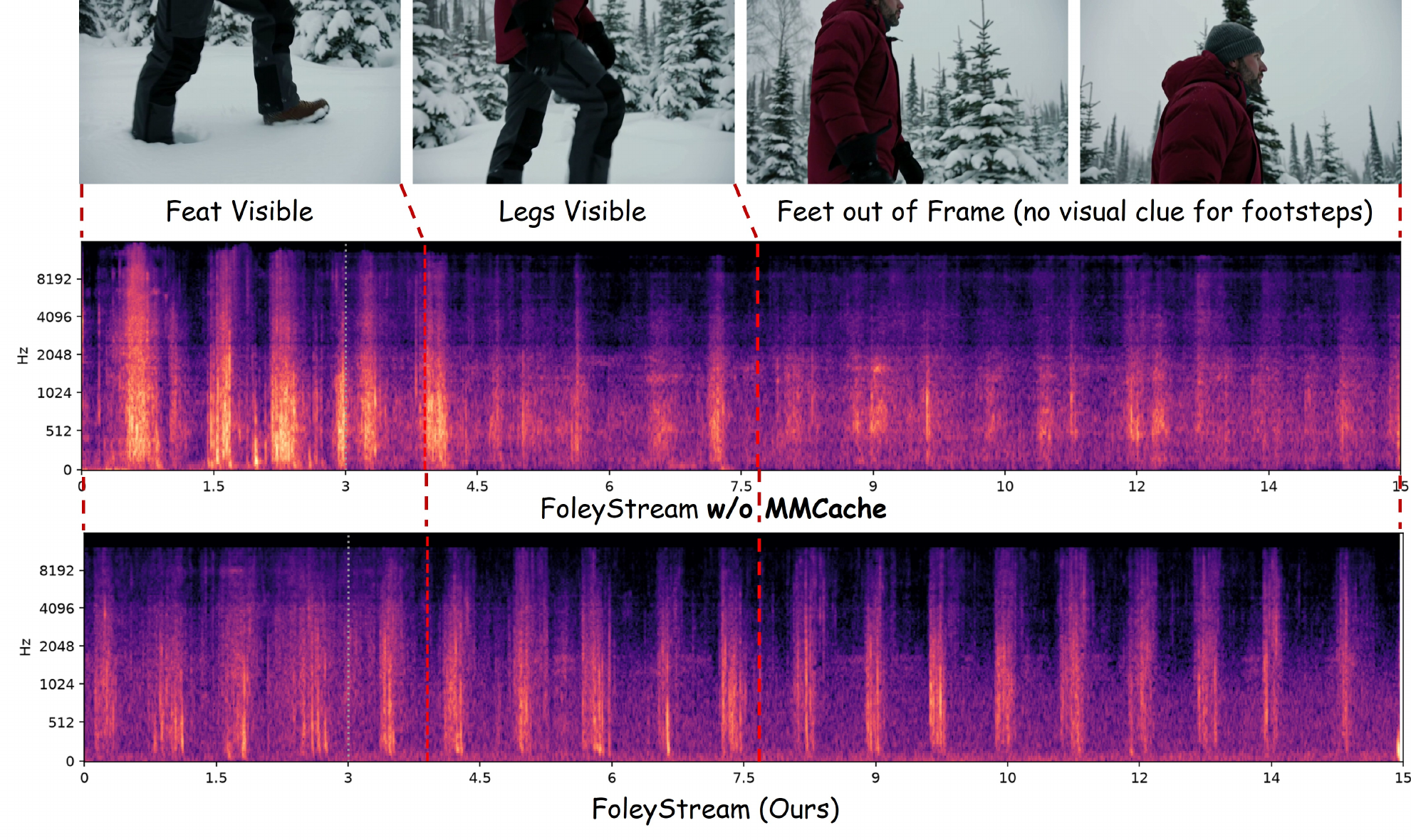}
        \caption{Ablation study of MMCache. As the camera pans upward and the feet of a person walking through snow leave the frame, footstep transients fade without MMCache, whereas FoleyStream with MMCache maintains a consistent footstep rhythm.}
        \label{fig:mmcache_ablation}
\end{figure}
% \begin{figure*}
% 	\centering
%     	% \vspace{-5mm}
% 	\includegraphics[width=1.0\textwidth]{Figs/chunk_case.pdf}
% 	\caption{Qualitative comparison with segment-wise bidirectional V2A models and the causal V-AURA baseline on a 30-second video. Zooming in on the boxed regions at 10 s and 20 s reveals discontinuities in the audio spectrogram at segment transitions.}
% 	\label{fig:seg}
% \end{figure*}
\subsection{Ablation Study} 
The ablation study is shown in Tab.~\ref{tab:ablation}. Removing the MMCache restricts the causal model to the current visual chunk, hindering its ability to maintain historical context and leading to decreased performance. Furthermore, excluding the semantic and temporal alignment losses results in decreased semantic consistency and temporal alignment, respectively, suggesting their role in effective visual grounding.

We further provide audio spectrogram visualizations to illustrate the importance of MMCache. As shown in Fig.~\ref{fig:mmcache_ablation}, the video initially shows a person walking through snow. As the camera pans upward, the feet move out of frame, removing direct visual cues for footsteps. Without MMCache, footstep transients weaken or disappear, disrupting rhythmic continuity. Such discontinuities can also arise when bidirectional V2A models generate audio independently for each segment. By retaining audiovisual history, FoleyStream preserves consistent footstep patterns even after the feet leave the frame, maintaining acoustic continuity throughout the sequence.

\subsection{Integrating with Streaming Visual Models}
We validate the compatibility of FoleyStream with two causal video models (LongLive~\cite{yang2025longlive} and SVI~\cite{2025svi}) by integrating FoleyStream as the video-to-audio generation branch. In each case, FoleyStream takes the causal visual chunks produced by the video model as input and generates the corresponding audio chunks sequentially in a streaming manner. As shown in Fig.~\ref{fig:with_gen}, FoleyStream achieves better temporal alignment and acoustic continuity than offline bidirectional models for 30-second audiovisual synthesis. FoleyStream facilitates an online causal generation scheme, enabling the model to synthesize audio streams chunk-by-chunk concurrently with the visual generation process.

\subsection{Generalization to Real-World Videos}
FoleyStream retains the acoustic priors of its pretrained bidirectional V2A model, enabling it to generate synchronized Foley for diverse video streams. In gunfight scenes, it aligns gunshots with muzzle flashes. In fight scenes, it times impact sounds to the moment a strike lands. These priors also transfer to animation, where FoleyStream generates sound effects that follow stylized character movements and interactions. We provide additional audiovisual demos on our project webpage.

\section{Conclusion}
In this paper, we propose FoleyStream, a causal video-to-audio framework for real-time streaming audio generation. Through architectural adaptation and causal training, FoleyStream enables chunk-level autoregressive generation while preserving pretrained acoustic priors. Our Multi-Modal Caching mechanism integrates audio and visual histories and refreshes the audio cache using current visual input to support long-horizon coherence. An Audio-Visual Alignment Loss encourages semantic consistency and fine-grained temporal synchronization with visual events. To integrate FoleyStream with causal video models, we introduce a dual-device asynchronous pipeline with a test-time scaling strategy that uses otherwise idle compute to improve audio quality while preserving steady-state audiovisual generation throughput. Experiments on our long-video benchmark show that FoleyStream generates temporally coherent audio that aligns with visual events.

{
    \small
    \bibliographystyle{ieeenat_fullname}
    \bibliography{main}
}

\end{document}